\documentclass[journal,twoside]{IEEEtran}

\IEEEoverridecommandlockouts                              % This command is only needed if 
\usepackage{amssymb}  % assumes amsmath package installed
\usepackage{amsmath}
\usepackage{cite}

\usepackage{graphicx}
\usepackage{lipsum}
\usepackage{mathtools}
\usepackage{cuted}
\usepackage[T1]{fontenc}
\usepackage[utf8]{luainputenc}
\usepackage{amsbsy}
\usepackage{algorithm}
\usepackage{algpseudocode}
\usepackage{algpascal}
\usepackage{bm}
\usepackage[font=small,skip=0pt]{caption}
\usepackage{cite}
\usepackage{epsfig}
\title{\LARGE \bf
Geometric Suppression of Passive S-shaped Deformation for Stiffness Enhancement in Rod-Driven Continuum Robots
}

\author{Yilun Wang$^{1}$ Ryusuke Yamamoto$^{1}$ Yasutaka Nakashima$^{1}$ Motoji Yamamoto$^{1}$ Ayato Kanada$^{2}$%  

\thanks{This work was supported by the NSK Foundation for Advancement of Mechatronics, JSPS KAKENHI Grant Number 26K22451 and the Tateisi Science and Technology Foundation. }%Use only for final RAL version 
\thanks{
$^1$Y. Wang, R. Yamamoto, Y. Nakashima, M. Yamamoto are with the Department of Mechanical Engineering, Kyushu University, Fukuoka, Japan, 819-0395. 
{\tt\small }}% 
\thanks{
$^{2}$A. Kanada is with the Graduate School of Informatics and Engineering, The University of Electro-Communications, 1-5-1 Chofugaoka, Chofu-shi, Tokyo, 182-8585, Japan. 
{\tt\small (Corresponding author: kanada@uec.ac.jp).}} % 
\thanks{Digital Object Identifier (DOI): see top of this page.}
}

\begin{document}

\maketitle

%%%%%%%%%%%%%%%%%%%%%%%%%%%%%%%%%%%%%%%%%%%%%%%%%%%%%%%%%%%%%%%%%%%%%%%%%%%%%%%%
\begin{abstract}
Continuum robots are promising for operation in unstructured environments because of their flexibility and compliance, but their low structural lateral stiffness remains a major limitation. In this study, we propose a stiffness enhancement method for rod-driven continuum robots based on geometric suppression of passive S-shaped deformation modes. The proposed structure introduces intermediate disks that constrain local inclination and redistribute deformation into multiple segments. First, the lateral stiffness characteristics of the simplest two-disk structure are analytically derived using beam deformation theory. The analysis reveals that the lateral stiffness is maximized when the intermediate disk is placed near the region of largest passive inclination, achieving approximately 5.83 times higher stiffness than a conventional single-stage structure. The model is then generalized to multi-disk structures, and the predicted near-optimal disk spacing relationships are derived. In addition, the bending energy required for active deformation is analyzed to evaluate the trade-off between stiffness enhancement and actuation cost. Experimental validation using fabricated prototypes aligns with the theoretical predictions. The results indicate that the proposed method can substantially increase stiffness while requiring only a limited increase in bending energy.
\end{abstract}


%%%%%%%%%%%%%%%%%%%%%%%%%%%%%%%%%%%%%%%%%%%%%%%%%%%%%%%%%%%%%%%%%%%%%%%%%%%%%%%%
\section{Introduction}

\IEEEPARstart{R}{obotic} manipulators excel in structured environments but remain largely unsuitable for unstructured and human-centered applications that require safe and adaptive physical interaction. To address this limitation, continuum robots have attracted increasing attention as an alternative to conventional rigid-link manipulators. Inspired by biological structures such as octopus arms, elephant trunks, snakes, and plant stems, they possess continuously deformable bodies that enable compliant interaction with the environment~\cite{6661461,5371822,x33,x444}. 

\begin{figure}[t]
    \centering
    \includegraphics[width=0.95\linewidth]{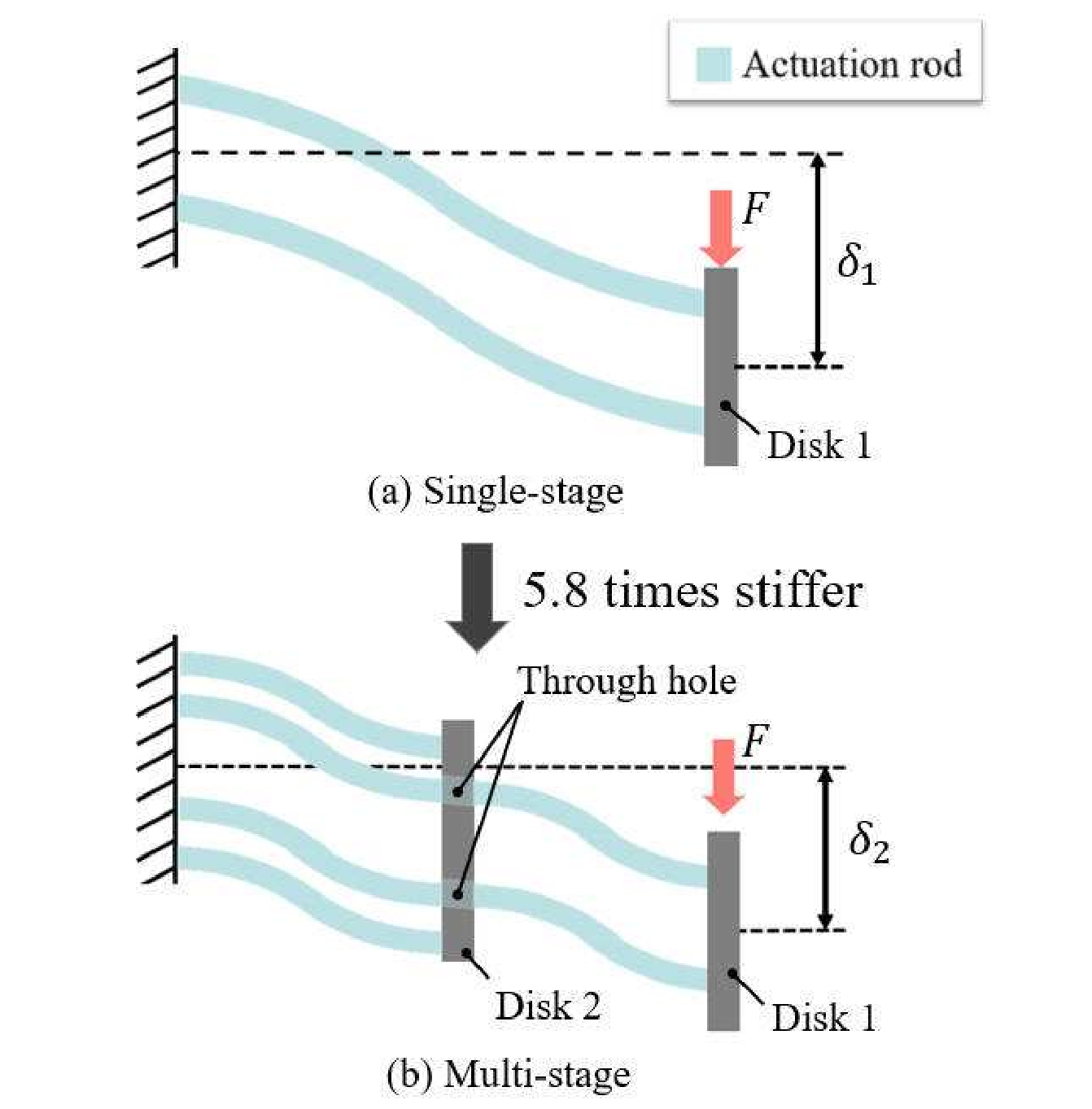}
    \caption{Schematic of passive S-shaped deformation and stiffness enhancement by geometric constraint. The actuation rod of Disk 1 passes through a hole provided in Disk 2, which maintains the distance between the actuation rods. (a) Conventional single-stage structure exhibiting passive S-shaped deformation. (b) Multi-stage structure suppressing the intermediate inclination through an additional disk.}
    \label{s-deformation}
\end{figure}

Despite these advantages, continuum robots inherently suffer from low lateral stiffness. Numerous approaches have therefore been proposed to improve stiffness~\cite{FAN2024102811}, including variable-stiffness materials such as shape memory alloys~\cite{8066453,10019780}, shape memory polymers~\cite{9226457,888}, low-melting-point materials~\cite{9258377,1010}, and jamming transitions~\cite{8668792,9982593}, as well as recent advances in tensegrity-based structures~\cite{Zhang2026}, variable-stiffness steerable instruments~\cite{Brumfiel2025}, and active stiffness control through antagonistic tendon actuation~\cite{10697135}. However, these approaches commonly rely on increasing material stiffness, augmenting actuator forces, or active feedback control, thereby increasing either actuation energy or system complexity.

\begin{figure*}[t]
    \centering
    \includegraphics[width=0.925\linewidth]{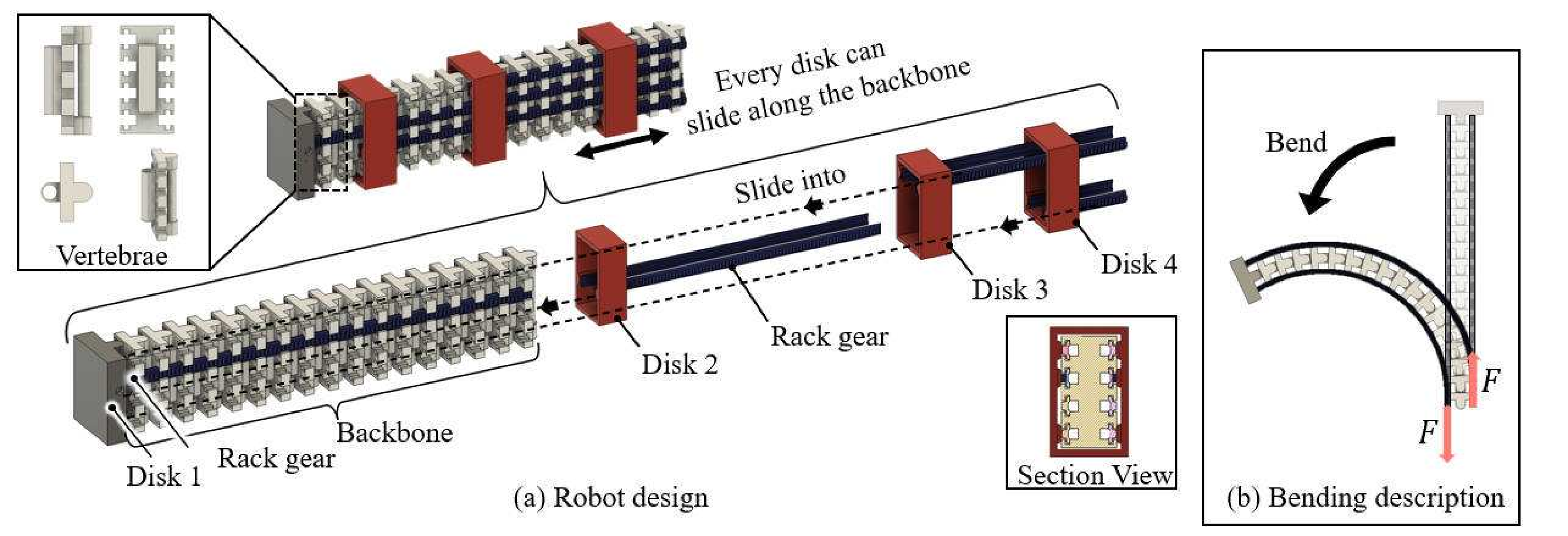}
    \caption{Mechanical structure of the proposed prototype robot. Differential actuation of the left and right actuation elements generates bending motion. All parts were 3D-printed, with the exception of the rack gear itself, which was purchased as a finished product whose module is 1.
}
    \label{Robot Assembly}
\end{figure*}

Another passive approach is to optimize the arrangement of actuation tendons or rods. Most continuum robots employ parallel actuation paths in which tendons or rods are routed approximately parallel to the backbone centerline~\cite{8606257}. When the proximal displacements are kept constant under lateral loading, these structures exhibit an S-shaped deformation mode with large lateral displacement but little change in distal orientation (Fig.~1(a)), resulting in inherently low lateral stiffness at the tip. Although inclined rod arrangements can improve tip stiffness, the achievable gain scales with the robot diameter~\cite{385101}, making them less effective for long, slender continuum robots. A comparison of representative stiffness enhancement approaches in terms of stiffness change, actuation, response, and structural complexity is summarized in Table~\ref{tab:method_comparison}.

\begin{table}[h]
\centering
\caption{Comparison of representative stiffness enhancement 
approaches for continuum robots~\cite{FAN2024102811} (T. represent "Tendon")}
\label{tab:method_comparison}
\resizebox{\columnwidth}{!}{%
\begin{tabular}{lcccc}
\hline
Approach & Stiffness & Actuation & Response & Complexity \\
\hline
T. antagonism & Small--Large & Active & Fast & Low \\
Jamming & Small--Very large & Active & Medium--Fast & Medium \\
Thermal & Small--Very large & Thermal & Slow & High \\
T. routing & Varies & Passive & Passive & Medium \\
Localized plates & Moderate & Manual & Passive & Low \\
\textbf{Proposed} & \textbf{Very large} & \textbf{Passive} & \textbf{Passive} & \textbf{Low--Moderate} \\
\hline
\end{tabular}%
}
\end{table}

In this study, we focus on this characteristic S-shaped deformation mode in rod-driven continuum robots and propose a structural approach for stiffness enhancement without significantly increasing actuation energy. Specifically, we observe that during S-shaped deformation, the largest angular deflection occurs near the middle section of the robot body. Based on this insight, we introduce a telescopic multi-stage continuum structure in which an intermediate disk is positioned near this region. This geometric constraint prevents the middle section from rotating freely, redistributing the deformation into two coupled S-shaped modes rather than a single global S-shape (Fig.~\ref{s-deformation}(b)), significantly improving lateral stiffness while preserving overall flexibility.

Although telescopic and multi-stage continuum structures are commonly employed in continuum robotics for extending workspace and improving maneuverability~\cite{DONG2017218,8279206}, and rigid plates have been incorporated into soft robots to achieve pre-programmable localized stiffness~\cite{Ma2023}, these approaches do not target the suppression of specific passive deformation modes, nor do they provide analytical conditions for optimal element placement. The proposed method reveals that lateral stiffness can be substantially improved not by increasing material rigidity, but by geometrically constraining passive deformation modes inherent to continuum structures. This perspective provides a structural design principle that complements existing stiffness enhancement approaches for continuum robots that simultaneously preserves compliance and enhances load-bearing capability.

To validate the proposed concept, we develop a mechanical model based on elastic deformation theory and analyze the relationship between geometric constraints and stiffness enhancement. Furthermore, we evaluate how the proposed structure affects the deformation energy required for active bending. Experimental verification is conducted using a prototype robot, demonstrating significant stiffness improvement with only a limited increase in actuation cost.

\section{Methods and Modeling}

\subsection{Robot Design}
Fig.~\ref{Robot Assembly} shows the prototype robot developed to investigate the stiffness characteristics associated with S-shaped deformation. Although the proposed stiffness enhancement principle is applicable to conventional rod-driven continuum robots with fixed intermediate disks, a flexible rack-gear-driven mechanism was adopted for ease of experimentally adjusting disk positions \cite{9697359}. This design allows systematic investigation of how the geometric arrangement of the disks influences the lateral stiffness.

The robot consists of a central backbone and removable intermediate disks inserted into the backbone. The backbone is composed of multiple vertebrae serially connected by pin joints. Each vertebra includes guiding grooves through which rack gears can pass. A distal disk (Disk 1) is attached at the tip of the backbone, and a pair of rack gears is connected to both sides of the disk. These rack gears pass through the guiding grooves of the vertebrae, and the robot bends when opposite-direction forces are applied to the left and right rack gears, as shown in Fig.~\ref{Robot Assembly}(b)~\cite{7353661}.

To investigate the effect of multi-stage structures, additional intermediate disks can be inserted from the proximal side of the backbone, each equipped with a pair of rack gears passing through the backbone. This modular architecture allows flexible adjustment of both the number and positions of the intermediate disks. In the present study, the prototype accommodates up to three intermediate disks. Throughout this paper, an $n$-disk structure refers to a configuration with one distal disk and $(n-1)$ intermediate disks; for example, the two-disk structure comprises Disk 1 and one intermediate disk (Disk 2).

\subsection{Stiffness Modeling of the Two-Disk Structure}

In this subsection, we analyze the lateral stiffness enhancement mechanism of the simplest multi-stage configuration consisting of one intermediate disk (two-disk structure). 

\begin{figure}[t]
    \centering
    \includegraphics[width=0.92\linewidth]{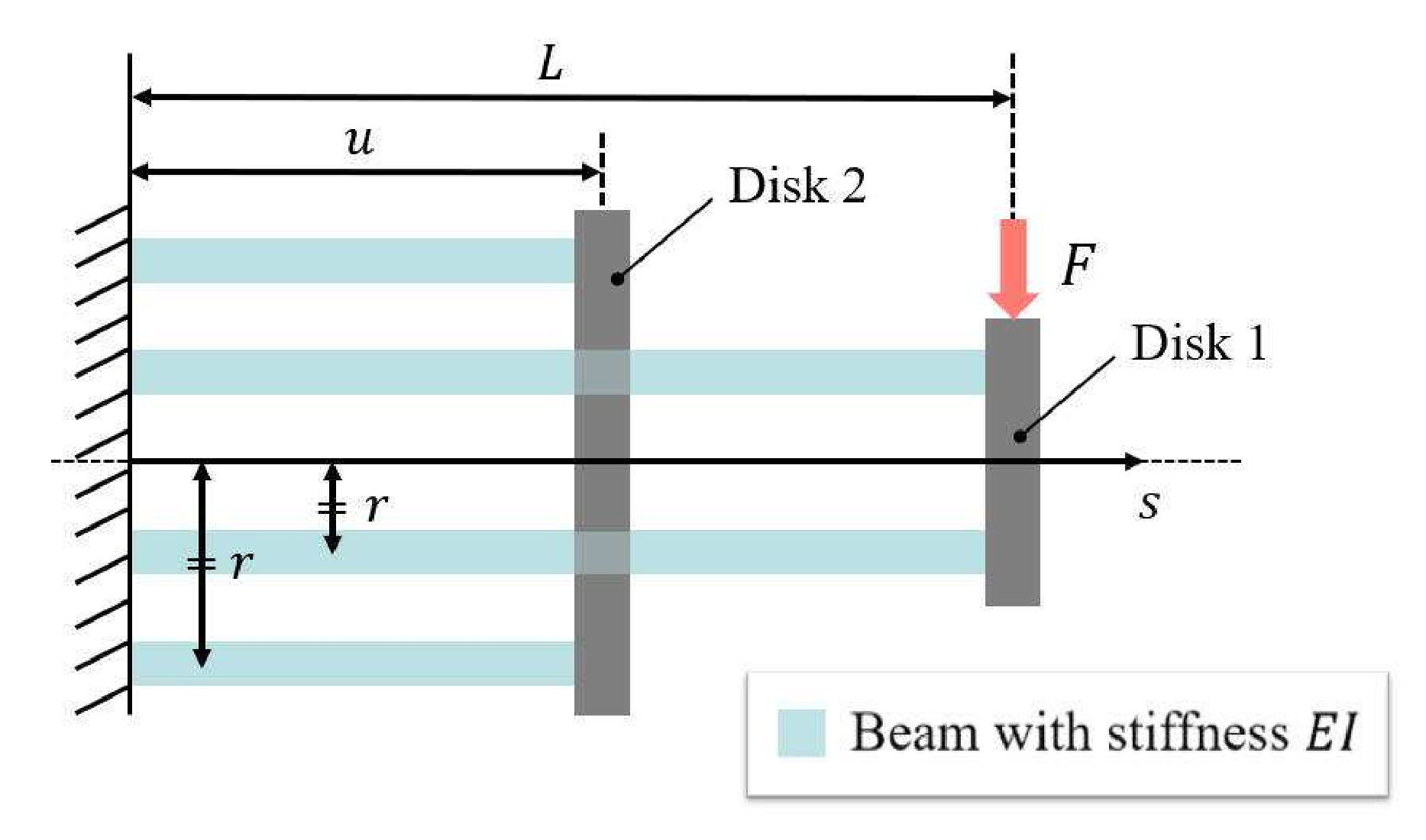}
    \caption{Simplified mechanical model of the two-disk structure used for stiffness analysis. To avoid visual overlap, the rack gears connecting different disks are positioned apart from one another.}
    \label{Robot Modeling}
\end{figure}

To derive the stiffness analytically, the proposed robot arm is simplified as shown in Fig.~\ref{Robot Modeling}. The actuation elements are modeled as elastic beams, while the disks are modeled as rigid bodies. The total arm length is denoted by $L$, the distance between the beam center and the actuation element is represented by $r$, and the arc-length coordinate along the beam is defined as $s$. The position of the intermediate disk (Disk 2) is denoted by $u$. Each beam is assumed to have bending rigidity $EI$.

The following assumptions are introduced for the analysis:
\begin{enumerate}
\item Friction between components is neglected.
\item Disk thickness is sufficiently small and therefore ignored.
\item Axial deformation of the actuation elements is sufficiently small compared with bending deformation.
\item The actuation elements are modeled as beams with axial spring constant $k$ to account for axial force transmission.
\end{enumerate}

\begin{figure}[t]
    \centering
    \includegraphics[width=0.92\linewidth]{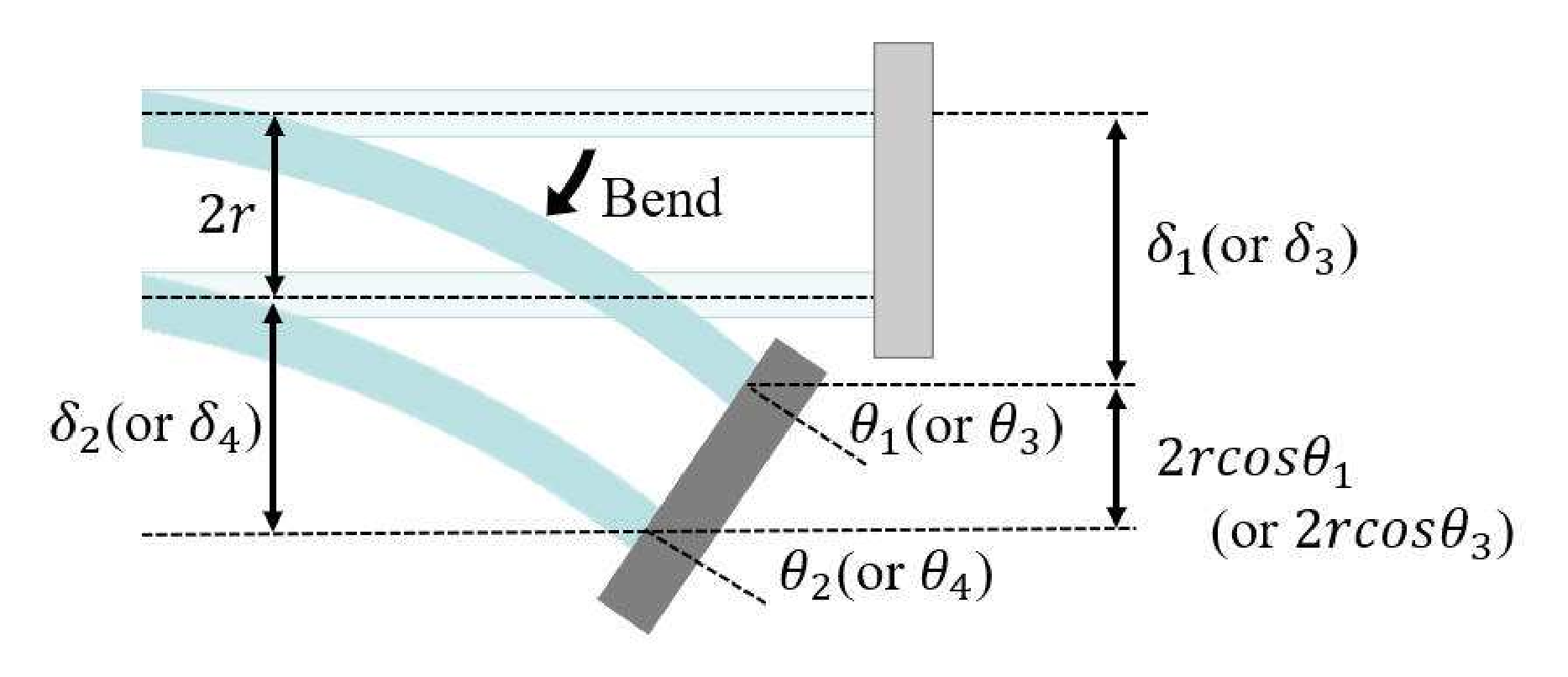}
    \caption{Geometric relationship between displacement and rotation of the actuation elements connected to each disk.}
    \label{Relationship of displacement.eps}
\end{figure}

\begin{figure*}[t]
    \centering
    \includegraphics[width=0.95\linewidth]{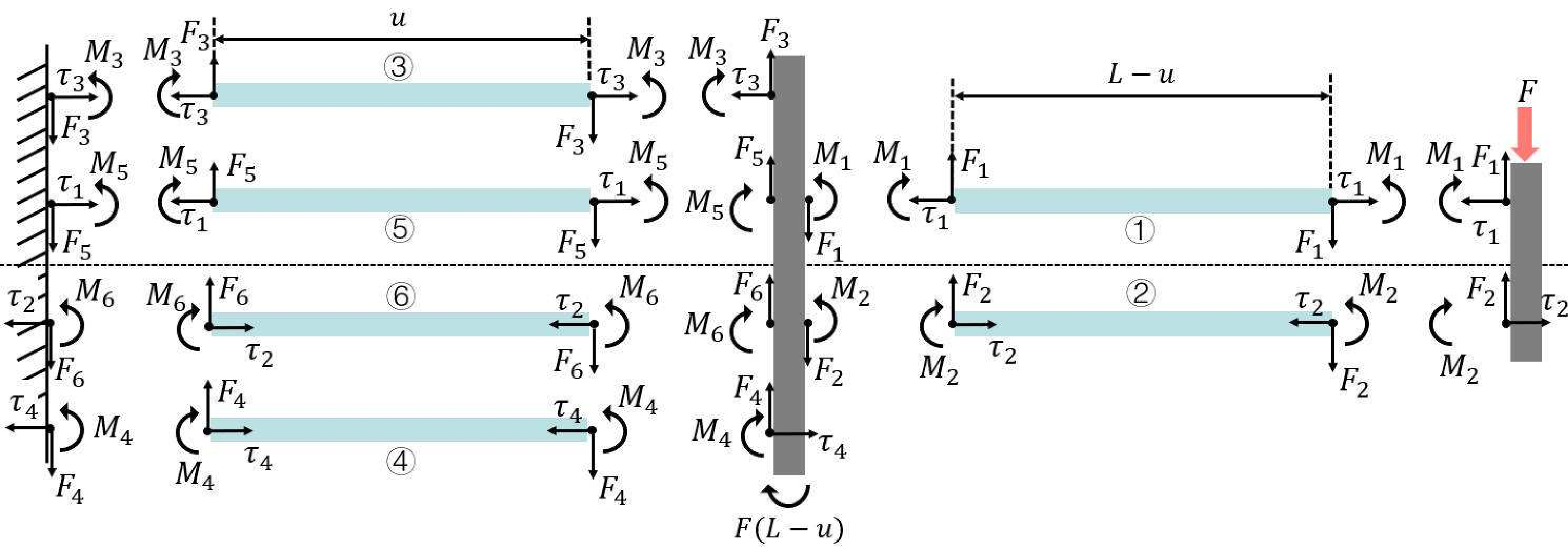}
    \caption{Forces and moments acting on the actuation elements and disks.}
    \label{Relation of Force and Moment}
\end{figure*}

Fig.~\ref{Relationship of displacement.eps} illustrates the geometric relationship between the displacement and rotation of the actuation elements connected to each disk. Let $\theta_1$, $\theta_2$, $\delta_1$, and $\delta_2$ denote the rotations and displacements associated with Disk 1, while $\theta_3$, $\theta_4$, $\delta_3$, and $\delta_4$ correspond to Disk 2. The geometric compatibility conditions are expressed as
\begin{equation}
    \begin{cases}
        \delta_1 - \delta_2 = 2r(1 - \cos\theta_1) \\
        \delta_3 - \delta_4 = 2r(1 - \cos\theta_3)
    \end{cases}
\end{equation}
The forces and moments acting on the actuation elements and disks are shown in Fig.~\ref{Relation of Force and Moment}. From the static equilibrium conditions at Disk 1, the force and moment balance equations are obtained as
\begin{equation}
    F_1 + F_2 = F, \quad \tau_1 + \tau_2 = 0, \quad M_1 + M_2 = 2r\tau_1
\end{equation}
Similarly, the force and moment balance equations for Disk 2 are as follows.
\begin{equation}
    \begin{split}
        \sum_{i=3}^6 F_i &= F, \quad \tau_3 + \tau_4 = 0 \\
        F(L - u) &+ \sum_{i=3}^6 M_i = M_1 + M_2 + 2r\tau_3
    \end{split}
\end{equation}
Next, the bending moments acting on each beam segment are derived using free-body equilibrium. For the proximal beam segments ($0 \leq s < u$), corresponding to beams 3--6, the bending moment distribution is written as
\begin{equation}
M{(s)} = M_m - F_m(u - s) \quad (m = 3, 4, 5, 6)
\end{equation}
Similarly, for the distal beam segments ($u \leq s \leq L$), corresponding to beams 1 and 2, the bending moments become
\begin{equation}
    \begin{cases}
        M{(s)} = M_1 - F_1(L - s) \\
        M{(s)} = M_2 - F_2(L - s)
    \end{cases}
\end{equation}
Substituting these moment distributions into the beam bending equation and integrating with respect to $s$ yields the rotation angle $\theta{(s)}$ of each beam segment. Further integration provides the displacement $\delta{(s)}$. By applying the boundary conditions and geometric compatibility conditions at Disk 1 and Disk 2, the rotation angles at each disk are derived as 
\begin{equation}
-EI\theta_{m}(s) = \frac{F_m}{2}s^2 + (M_m - F_m u)s \quad (m = 3, 4, 5, 6)
\end{equation}
Then, by integrating $\theta{(s)}$ once more with the boundary condition $\delta{(0)} = 0$, $\delta{(s)}$ can be determined as follows.
\begin{equation}
-EI\delta_{m}(s) = \frac{F_m}{6}s^3 + \frac{M_m - F_m u}{2}s^2 \quad (m = 3, 4, 5, 6)
\end{equation}
Similarly, for beams \textcircled{1} and \textcircled{2}, by substituting the differential equation of bending into Eq. (5) and integrating with respect to s, we obtain $\theta{(s)}$. Combining this with the condition that $\theta{(s=u)}$ must be consistent with that of the other beams, $\theta{(s)}$ can be expressed as follows.
\begin{equation}
    \begin{split}
        -EI\theta_{a}(s) = &\dfrac{F_a}{2}s^2 + (M_a - F_a L)s - \dfrac{(F_a + F_b)}{2}u^2 \\
        &+ (M_b - M_a - F_a L)u
    \end{split}
\end{equation}
where $(a, b) \in \{(1, 3), (1, 5), (2, 4), (2, 6)\}$. By integrating with respect to $s$, we can obtain $\delta{(s)}$ from $\theta{(s)}$. Similarly, based on the condition that $\delta{(s)}$ of related beams such as \textcircled{1} and \textcircled{5}, $\delta{(s)}$ can be expressed as follows.
\begin{equation}
    \begin{split}
        -EI\delta_{a}(s) &= \dfrac{F_a}{6}s^3 + \dfrac{(M_a - F_a L)}{2}s^2 \\
        &\quad + \left[(M_b - M_a - F_a L)u - \dfrac{(F_a + F_b)}{2}u^2\right]s \\
        &\quad + \left(\dfrac{F_a}{3} + \dfrac{F_b}{6}\right)u^2 + (M_a - M_b - F_a L)
    \end{split}
\end{equation}
Beams connected to Disk 2 are fixed at $s = u$, and beams connected to Disk 1 are fixed at $s = L$. By applying the geometric compatibility conditions that the inclinations of these beams must be consistent at each disk, a system of equations for $\theta_{1}(L)$ and $\theta_{3}(u)$ is obtained. Solving this system yields:
\begin{align}
\theta_{1}(L) =& \dfrac{Fkr^2(u^3 - 2Lu^2 + L^2u) + FEI(u^2 - 2Lu + 2L^2)}{4k^2r^4(-u^2 + Lu) - 8kr^2LEI + 8E^2I^2}\\
\theta_{3}(u) =& \dfrac{Fkr^2(-Lu^2 + L^2u) + FEI(-u^2 + 2Lu)}{4k^2r^4(-u^2 + Lu) - 8kr^2LEI + 8E^2I^2}
\end{align}
When the axial stiffness of the actuation elements is sufficiently large $(k \rightarrow \infty)$, the disk inclinations converge to zero. Under this condition, axial tensions are generated within the actuation elements to suppress the intermediate inclination responsible for the S-shaped deformation mode. The resulting tensions are expressed
\begin{equation}
    \begin{cases}
        \displaystyle\lim_{k\to\infty} \tau_1  = \dfrac{F(L-u)}{4r} \\[12pt]
        \displaystyle\lim_{k\to\infty} \tau_3 = \dfrac{FL}{4r}
    \end{cases}
\end{equation}
Finally, substituting these relations into the displacement equations yields the tip displacement under an external tip load:
\begin{equation}
    \delta_{1}(L) = \dfrac{F\left(-u^3 + 6Lu^2 - 6L^2u + 2L^3\right)}{48EI}
\end{equation}
Tip displacement due to the load applied at the tip when Disk 2 does not exist: $\delta_{\rm disk1}(\it L)$ can be expressed as follows by substituting $u=0$ into Eq. (13) 
\begin{equation}
    \delta_{\mathrm{disk1}}(L) = \dfrac{FL^3}{24EI}
\end{equation}
To quantitatively evaluate the effectiveness of the lateral stiffness enhancement achieved by adding the intermediate disk, we introduce the stiffness improvement ratio $V$, defined as the ratio of the tip stiffness of the proposed structure to that of the conventional single-stage structure without an intermediate disk. Since stiffness is inversely proportional to displacement under a constant external load, $V$ can be determined by dividing $\delta_{\mathrm{disk1}}(L)$ by the tip displacement of the proposed structure $\delta_{1}(L)$ as follows:
\begin{equation}
    V = \dfrac{2L^3}{-u^3 + 6Lu^2 - 6L^2u + 2L^3}
\end{equation}
From this relationship, the lateral stiffness is maximized when $u = (2 - \sqrt{2})L$ which corresponds to approximately 58.6\% of the total arm length. Under this condition, the stiffness reaches $3 + 2\sqrt{2}$ ($\approx 5.83$) times that of the conventional single-stage structure.

This result is particularly notable because the stiffness enhancement is substantially larger than that obtained by simply increasing the number of parallel beams. For example, when $u=L$, the proposed structure becomes equivalent to four beams arranged in parallel along the entire length, which theoretically increases the lateral stiffness only by a factor of two. In contrast, the stiffness reaches approximately 5.83 times when the intermediate disk is placed near the region where the passive S-shaped deformation generates the largest inclination. This indicates that the stiffness enhancement originates not only from the increased number of beams, but also from geometric suppression of the passive deformation mode itself.

\subsection{Generalization to Multi-Disk Structures}

\begin{figure}[t]
    \centering
    \includegraphics[width=0.92\linewidth]{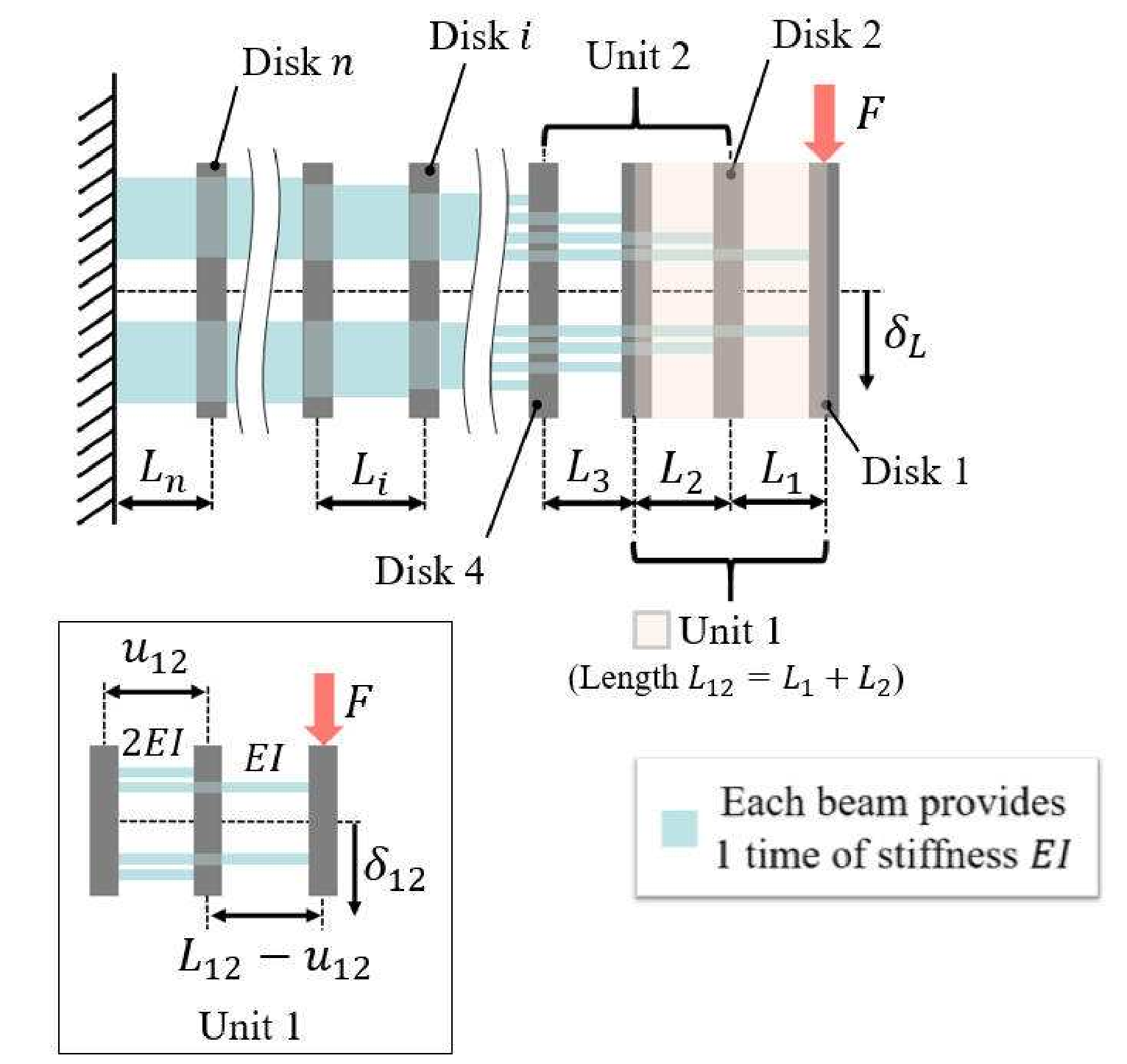}
    \caption{Derivation of the generalized multi-disk model based on superposition of local deformation components.}
    \label{Derivation of multi disk situation}
\end{figure}

The previous subsection derived the stiffness characteristics of the simplest two-disk configuration. We next extend this concept to structures with multiple intermediate disks in order to investigate how the lateral stiffness scales as the number of disks increases.

A rigorous derivation of the complete multi-disk system becomes increasingly complicated as the number of disks increases because the force and displacement constraints among all disks are strongly coupled. Therefore, instead of deriving the full coupled solution directly, we focus only on the configuration that maximizes stiffness.

First, it should be noted that Eq.~(13) can be rewritten as the summation of the deformation of two beam segments:
\begin{equation}
\delta_1(L) = \dfrac{F(L-u)^3}{24EI} + \dfrac{Fu^3}{24(2EI)}
\end{equation}
This expression indicates that the deformation of the two-disk structure can be interpreted as the superposition of two local deformation modes: a distal segment with length $(L-u)$ and a proximal segment with length $u$. This interpretation enables the multi-disk structure to be modeled as a recursive combination of local two-disk units.

Based on this interpretation, with $L_m(m=1,2,3...n)$ denoting the length between corresponding disks shown in Fig.~\ref{Derivation of multi disk situation}, the tip displacement of a $n$-disk structure $\delta_L$ subjected to a tip load $F$ is approximated as the summation of the deformation of each segment, as shown in the following equations:
\begin{equation}
    \begin{cases}
        \Delta\delta_L = \displaystyle\sum_{i=1}^{n} \dfrac{F(L_i)^3}{24(iEI)} \\[12pt]
        L_1 + L_2 + \cdots + L_n = L
    \end{cases}
\end{equation}

We next consider the disk arrangement that minimizes this total displacement. Since the total displacement is represented by the summation of local segment deformations, the optimization problem can be approximated by independently minimizing each local deformation component.

For this purpose, we define a local two-disk pair as a unit. For example, the structure formed by Disk 1 and Disk 2 is defined as Unit 1, while the structure formed by Disk $i$ and Disk $i+1$ is defined as Unit $i$.

Let $L_{12}=L_1+L_2$ denote the total length of Unit 1. The local displacement generated within this unit is expressed as
\begin{equation}
    \delta_{12} = \dfrac{F(L_{12} - u_{12})^3}{24EI} + \dfrac{Fu_{12}^3}{24(2EI)}
\end{equation}
Differentiating Eq.~(18) with respect to $u_{12}$ yields the condition that minimizes the local displacement:
\begin{equation}
    \dfrac{u_{12}}{L_{12}} = \dfrac{L_2}{L_1 + L_2} = 2 - \sqrt{2}
\end{equation}
This result is identical to the predicted near-optimal condition derived for the two-disk structure in the previous subsection. Therefore, by recursively applying the same minimization principle to all adjacent disk pairs, the predicted near-optimal disk spacing relationship for the general multi-disk structure becomes
\begin{equation}
    \dfrac{L_i}{L_{i-1} + L_i} = i - \sqrt{i(i-1)} \\
\end{equation}
The segment length of the $i$-th stage among a $n$-disk structure can be expressed as
\begin{equation}
    L_i = \dfrac{\sqrt{i}L}{\sum_{j=1}^{n} \sqrt{j}}
\end{equation}
Using these relationships, the predicted near-optimal disk spacing configurations for structures consisting of two to four disks are summarized in Table~\ref{tab:disk_lengths}.

The resulting stiffness improvement ratios relative to the conventional single-stage structure are approximately 5.83, 17.2, and 37.8 for the two-, three-, and four-disk configurations, respectively. These results indicate that the proposed geometric constraint mechanism can significantly enhance stiffness as the number of disks increases. 

It should be noted that although minimizing each local component independently does not, in general, guarantee that the stiffness of the entire structure is maximized, and we have not established this equivalence analytically. However, an exhaustive numerical search over the admissible disk positions confirmed that the spacing predicted by Eq.~(21) coincides with the stiffness maximum for the three- and four-disk configurations.

\begin{table}[h]
\centering
\caption{Predicted Near-Optimal Disk Spacing Configurations for Maximum Stiffness}
\label{tab:disk_lengths}
\footnotesize
\setlength{\tabcolsep}{2pt}
\renewcommand{\arraystretch}{2}
\begin{tabular}{ccccc}
\hline
No. of Disks & $L_1$ & $L_2$ & $L_3$ & $L_4$ \\
\hline
2 & $\frac{L}{1+\sqrt{2}}$ & $\frac{\sqrt{2}L}{1+\sqrt{2}}$ & --- & --- \\
3 & $\frac{L}{1+\sqrt{2}+\sqrt{3}}$ & $\frac{\sqrt{2}L}{1+\sqrt{2}+\sqrt{3}}$ & $\frac{\sqrt{3}L}{1+\sqrt{2}+\sqrt{3}}$ & --- \\
4 & $\frac{L}{1+\sqrt{2}+\sqrt{3}+2}$ & $\frac{\sqrt{2}L}{1+\sqrt{2}+\sqrt{3}+2}$ & $\frac{\sqrt{3}L}{1+\sqrt{2}+\sqrt{3}+2}$ & $\frac{2L}{1+\sqrt{2}+\sqrt{3}+2}$ \\
\hline
\end{tabular}
\end{table}

\subsection{Analysis of Bending Energy}

The previous subsection showed that the proposed multi-stage structure can substantially increase lateral stiffness. However, it is not sufficient because if the actuation energy required for bending increases proportionally, the result would be equivalent to merely increasing the structural rigidity of the robot by using thicker rods or stiffer materials. Therefore, in addition to stiffness enhancement, it is important to evaluate how the proposed structure affects the energy required for active deformation.

In this subsection, we analyze the bending energy of the multi-stage structure and compare its increase with the corresponding stiffness improvement. Ideally, the structure should achieve a large increase in stiffness while requiring only a limited increase in actuation energy for intentional bending.

\begin{figure}[t]
    \centering
    \includegraphics[width=0.92\linewidth]{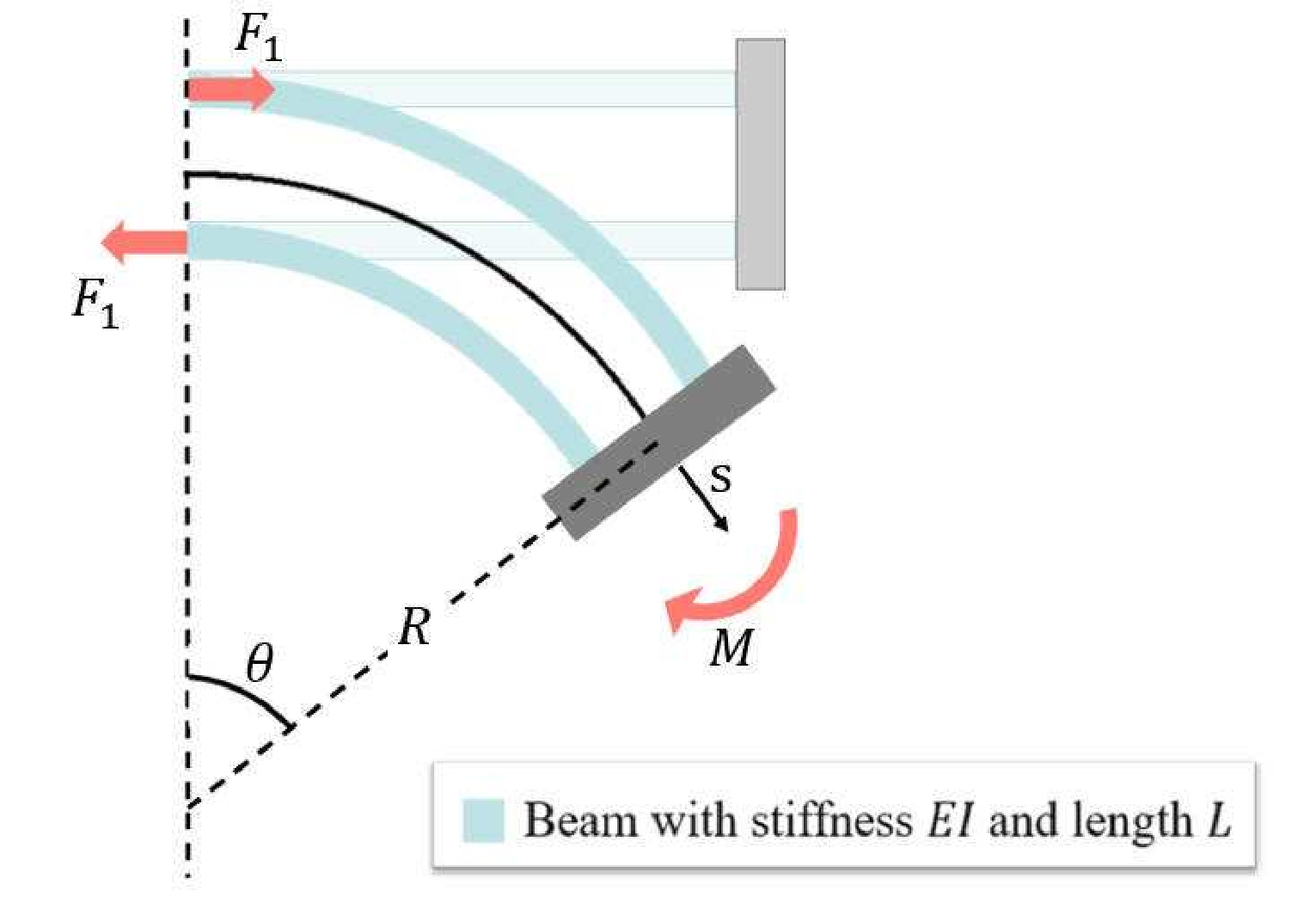}
    \caption{Constant-curvature bending model used for bending energy analysis.}
    \label{Bending torque}
\end{figure}

As shown in Fig.~\ref{Bending torque}, we first consider a robot arm consisting only of Disk 1. Assuming a constant curvature radius $R$ and arc angle $\theta$~\cite{YANG2021104429} , the stored bending energy is given by 
\begin{equation}
U = \frac{EI\theta}{2R}
\end{equation}
When the arm undergoes an additional infinitesimal deformation $\Delta\theta$, the increase in bending energy must balance the work generated by the actuation forces acting on both sides, $2F_1R\Delta\theta$. From this relationship, the required actuation torque per side becomes
\begin{equation}
F_1R = \frac{EI}{4R}
\end{equation}
Extending this principle to the multi-stage structure with $n$ disks, the bending moment generated in the segment between the $(i-1)$-th and $i$-th disks is expressed as
\begin{equation}
M_i = \frac{iEI}{R}
\end{equation}
The total bending energy stored in the robot is then obtained by integrating the strain energy of each segment:
\begin{equation}
U = \sum_{i=1}^{n} \frac{(i \cdot EI/R)^2}{2(i \cdot EI)} L_i = \sum_{i=1}^{n} \frac{i \cdot EI}{2R^2} L_i
\end{equation}

Using Eq.~(25) together with the predicted near-optimal disk spacing derived in the previous subsection, the bending energy ratios and stiffness improvement ratios for structures consisting of two to four disks are summarized in Table~\ref{tab:stiffness_energy}.

The table shows the increase in bending energy required to actively deform the robot compared with the conventional single-stage structure. Although the stiffness increases dramatically as the number of disks increases, the increase in bending energy remains relatively moderate. For example, the four-disk structure achieves approximately 37.8 times higher stiffness while requiring only 2.77 times larger bending energy. These results indicate that the proposed method enhances stiffness far more efficiently than simply increasing structural rigidity.

\begin{table}[h]
\centering
\caption{Theoretical Stiffness Ratios and Bending Energy Ratios under Predicted Near-optimal Spacing Conditions}
\label{tab:stiffness_energy}
\begin{tabular}{ccc}
\hline
Number of Disks (-) & Stiffness Ratio (-) & Energy Ratio (-)\\
\hline
2 & 5.83 & 1.59 \\
3 & 17.2 & 2.18 \\
4 & 37.8 & 2.77 \\
\hline
\end{tabular}
\end{table}

%ここまでOK
\section{Experimental Validation}

\begin{figure}[t]
    \centering
    \includegraphics[width=0.95\linewidth]{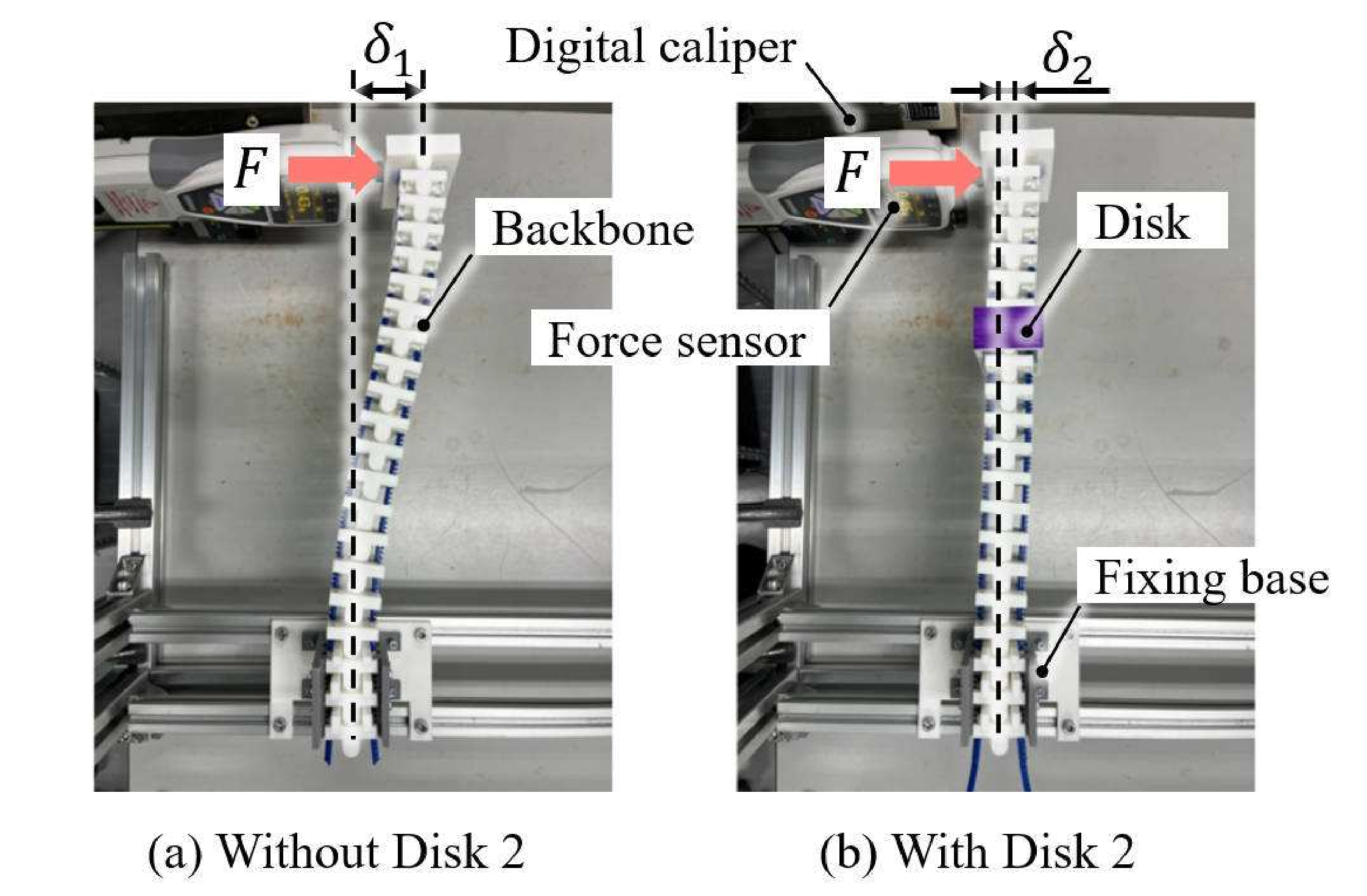}
    \caption{Experimental setup for stiffness measurement.}
    \label{setup for stiffness}
\end{figure}

\begin{figure}[t]
    \centering
    \includegraphics[width=0.92\linewidth]{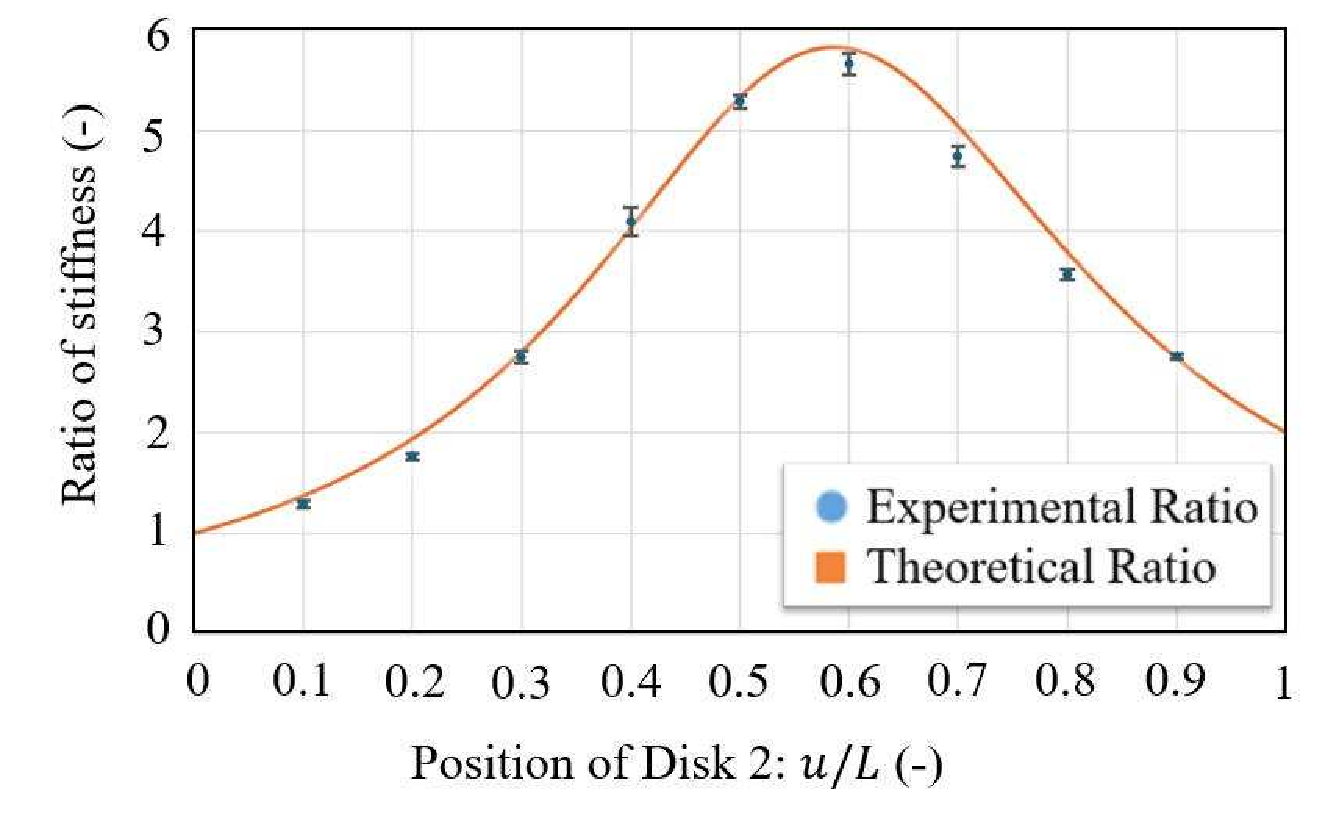}
    \caption{Comparison between the theoretical and experimental stiffness ratios obtained by varying the position of Disk 2}
    \label{comparison of theory and experiment on stiffness of position}
\end{figure}

\subsection{Validation of Stiffness Enhancement}
To validate the proposed stiffness model, experiments were first conducted for the two-disk structure while varying the position of Disk 2. The experimental setup is shown in Fig.~\ref{setup for stiffness}. The prototype had a total length of 322~mm from the base to the tip and was rigidly fixed at its base. A force sensor attached to a digital caliper was used to apply lateral displacement to the tip while measuring the corresponding reaction force.

In the experiments, Disk 2 was installed at nine different positions along the arm, with an interval of one-tenth of the total arm length between adjacent positions. For each configuration, the tip displacement was increased from 0 to 50~mm in increments of 5~mm, and the corresponding reaction force was recorded. Each experiment was repeated five times.

The stiffness was obtained by linearly approximating the relationship between measured displacement and reaction force. The stiffness ratio was defined as the stiffness for each Disk 2 position normalized by the average stiffness of the single-stage structure without Disk 2, which was measured to be $0.2315 \pm 0.0085$~N/mm. The theoretical predictions and experimental results are compared in Fig.~\ref{comparison of theory and experiment on stiffness of position}. Linear fitting of the experiment data over the interval of 5-50~mm yielded $R^2 > 0.99$ for all configurations, showing good agreement with the analytical model.

Next, experiments were conducted for structures consisting of three to four disks. In these cases, independently varying all intermediate disk positions becomes increasingly difficult because the number of parameters rapidly increases. Therefore, instead of exhaustively searching all configurations, only the disk arrangements predicted to achieve maximum stiffness were evaluated based on the predicted near-optimal spacing derived in Table~II.

As summarized in Table~IV, although the error gradually increases as the number of disks increases, the experimental results overall exhibit the same tendency as the theoretical predictions.

\begin{table}[h]
\centering
\caption{Comparison between Theoretical and Experimental Stiffness Ratio}
\label{tab:stiffness_comparison}
\begin{tabular}{cccc}
\hline
No. of Disks (-) & Theoretical (-) & Exp. Mean $\pm$ Std (-) & Error (\%) \\
\hline
2 & 5.83 & $5.71 \pm 0.12$ & 2.1 \\
3 & 17.2 & $15.5 \pm 0.44$ & 9.9 \\
4 & 37.8 & $31.1 \pm 1.03$ & 17.7 \\
\hline
\end{tabular}
\end{table}

\subsection{Validation of Bending Energy Increase}

\begin{figure}[t]
    \centering
    \includegraphics[width=0.92\linewidth]{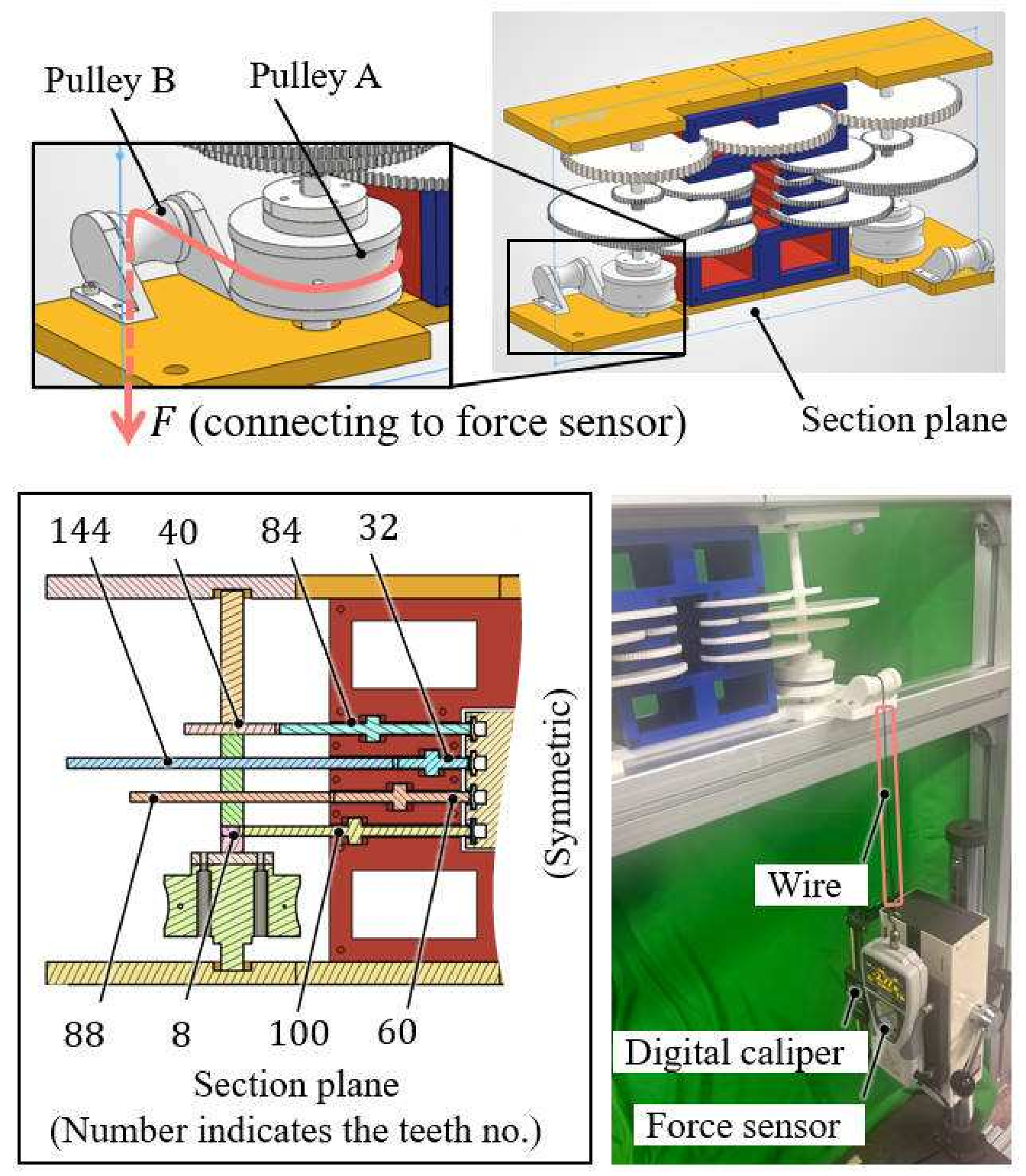}
    \caption{Experimental setup for bending energy evaluation.}
    \label{energy experiment set}
\end{figure}

To experimentally evaluate the bending energy of the proposed structure, the prototype shown in Fig.~\ref{Robot Assembly} was actuated using the gear transmission mechanism shown in Fig.~\ref{energy experiment set}. Under the predicted near-optimal stiffness condition derived in Section II-B, the relative positions of the disks are uniquely determined. Therefore, rather than independently controlling each disk, multiple gears connected to a common shaft were designed to move the intermediate disks synchronously, thereby reducing the system complexity.

The gear ratios were designed based on the disk spacing listed in Table~II such that the relative distances between adjacent disks approximately satisfy the theoretically derived stiffness-maximizing configuration. Because these spacing ratios are mechanically determined by the transmission, they are preserved as the arm extends and retracts without requiring additional actuation or control. Since the robot has two degrees of freedom, extension and bending, identical gear sets are symmetrically arranged on both sides of the arm.

Each gear set is connected to a pulley system that converts the applied vertical force into a moment. The other end of the wire is connected to a force sensor mounted on a platform, whose displacement is measured using a digital caliper.

In the experiment, the zero-displacement position was defined as the point at which the wire became taut. A handle was then operated to move the force sensor downward, causing the wire to transmit this motion through the pulley system to the gear shaft. The gear shaft rotated the gears and thereby bent the robot arm. The applied force and corresponding displacement were recorded using the force sensor and digital caliper, respectively, and the bending energy was estimated from the resulting force-displacement relationship. To ensure that the number of disks was the only experimental variable, the arm length, initial posture, and total downward displacement of the force sensor were kept identical for all configurations. Each experiment was repeated five times for each disk configuration.

The experimental and theoretical bending energy ratios are summarized in Table~\ref{tab:energy_comparison}. Although some discrepancies remain, these can be attributed to the effects of the disk thickness discussed above and the elastic deformation of the 3D-printed gear shaft. In particular, part of the input energy may have been stored as elastic deformation of the shaft due to the unilateral force applied by the pulley system. Nevertheless, the increase in bending energy is substantially smaller than the corresponding increase in stiffness for all configurations, largely consistent with the theoretical prediction. 

\begin{table}[h]
\centering
\caption{Comparison of Theoretical and Experimental Bending Energy Ratios}
\label{tab:energy_comparison}
\begin{tabular}{cccc}
\hline
No. of Disks (-) & Theoretical (-) & Exp. Mean $\pm$ Std (-) & Error (\%) \\
\hline
2 & 1.59 & $1.62 \pm 0.04$ & 2.4 \\
3 & 2.18 & $2.39 \pm 0.07$ & 9.8 \\
4 & 2.77 & $2.51 \pm 0.06$ & 9.3 \\
\hline
\end{tabular}
\end{table}

\section{Discussion}

First, the multi-disk formulation approximates the deformation of each segment independently based on the assumption that the axial deformation of the actuation elements is negligible compared with the lateral deformation of the robot. In the present prototype, the ratio of the axial stiffness of the rack gear to the lateral stiffness of the robot exceeds $1.6\times10^{4}$ under the experimental conditions, supporting this assumption. 

Second, the analytical model neglects finite disk thickness, friction, and joint compliance. Each disk occupies approximately 6$\%$ of the total arm length, and this finite thickness is considered the main source of the increasing discrepancy between theoretical and experimental stiffness ratios as the number of disks increases. Other effects, including rack-gear friction and pin-joint compliance, are expected to be smaller under the present experimental conditions. However, their individual contributions have not been quantitatively separated. A more detailed model incorporating these effects would improve the prediction for larger numbers of disks.

Adding intermediate disks can substantially increase lateral stiffness, but it also introduces several trade-offs. In particular, increasing the number of disks reduces the maximum bending angle and reachable workspace, while the finite thickness of the disks causes increasing discrepancies between the theoretical and experimental stiffness ratios. For the present prototype, three intermediate disks appear to represent a practical limit. Task-level validation under application-relevant conditions also remains an important subject for future work. 

Finally, the present theoretical framework is developed for planar rod arrangements. The underlying geometric suppression mechanism is not inherently limited to planar structures and can also be applied to a bending component of a three-dimensional rod-driven continuum robot. However, in a three-dimensional configuration, the effective distance between actuation rods depends on the bending direction, and bending in different directions can become coupled. Therefore, the disk-spacing relationships derived from the planar model must be reformulated for three-dimensional configurations.

\section{Conclusion}

In this study, we proposed a stiffness enhancement method for rod-driven continuum robots based on geometric suppression of passive S-shaped deformation modes. By introducing intermediate disks that constrain local inclination, the proposed method achieves significant stiffness improvement without relying on material stiffening or additional actuation.

The stiffness characteristics of the two-disk structure were analytically derived, revealing a closed-form optimal disk placement at $u = (2-\sqrt{2})L$, which yields a 5.83-fold stiffness increase. This result was generalized to multi-disk structures, with lateral stiffness improvements of 17.2 and 37.8 times for three- and four-disk configurations, respectively. A bending energy analysis further demonstrated that these gains require only modest increases in actuation energy (up to 2.77 times for four disks), confirming a highly favorable stiffness-energy trade-off. Experimental validation using fabricated prototypes showed good agreement with the theoretical predictions across all configurations.

\bibliographystyle{IEEEtran}
\bibliography{reference}

\end{document}